\documentclass{article}
\usepackage{spconf,amsmath,graphicx,hyperref}

\usepackage{cite}
\usepackage{hyperref}
\usepackage{amsmath,amssymb,amsfonts}
\usepackage{graphicx}
\usepackage{textcomp}
\usepackage{multirow}
\usepackage{longtable}
\usepackage{xcolor}
\def\BibTeX{{\rm B\kern-.05em{\sc i\kern-.025em b}\kern-.08em
    T\kern-.1667em\lower.7ex\hbox{E}\kern-.125emX}}

\usepackage{algorithm}
\newcommand{\comment}[1]{}
\usepackage{algpseudocode}
\usepackage{multirow}
\usepackage{booktabs}
 \newcommand{\Var}{\mathrm{Var}}
\usepackage{amsthm}
\usepackage{arydshln}
  \ninept

\begin{document}

\title{Instance-Dependent Conformal Prediction with Temporal Adaptation for Time-Series Forecasting}


\name{Gilad Aviv  \qquad Yoli Shavit \qquad Jacob Goldberger}
\address{Faculty of Engineering, Bar-Ilan University, Israel}

\maketitle

\begin{abstract}
Time-series forecasting requires reliable uncertainty estimates for risk-aware decision making. 
Although conformal prediction provides model-agnostic prediction intervals with finite-sample, distribution-free coverage guarantees under exchangeability, applying it to time-series data is challenging because temporal dependence and nonstationarity generally violate exchangeability.
Existing conformal approaches for time series primarily adapt calibration to temporal distribution changes, while the resulting intervals may not adequately reflect the difficulty of individual forecast instances. We propose a conformal framework that combines two complementary forms of adaptation: instance-dependent adaptation, obtained by normalizing residuals using model-predicted uncertainty, and temporal adaptation, obtained through a continuously updated conformal calibration window. We instantiate the framework using probabilistic forecasting models whose predictive variance provides an input-dependent uncertainty estimate.
Experiments on standard multivariate time-series benchmarks show that the proposed approach maintains empirical coverage close to the target level while reducing average prediction-interval width by approximately 30\% relative to the CQR baseline.
Our code is available at \url{https://github.com/yolish/moe_unc_tsf}

\end{abstract}


\section{Introduction}

Time-series forecasting plays a central role in many scientific and operational applications, including weather prediction, energy management, transportation, finance, and healthcare. In such settings, an accurate point forecast alone is often insufficient: decision makers must also understand the uncertainty associated with each prediction. For example, in weather forecasting, the consequences of underestimating uncertainty may range from inefficient resource allocation to inadequate preparation for extreme events. Reliable prediction intervals are therefore essential for communicating forecast uncertainty and supporting risk-aware decision making.

Traditional approaches to uncertainty quantification typically rely on parametric assumptions about the forecast errors or on probabilistic models that explicitly estimate the conditional distribution of future observations. However, these assumptions may be difficult to verify and can lead to poorly calibrated uncertainty estimates when the forecasting model is misspecified or when the data distribution changes over time. These limitations are particularly important in modern time-series applications, where flexible machine-learning and deep-learning models can achieve high predictive accuracy but do not naturally provide prediction intervals with reliable statistical coverage.

Conformal Prediction (CP) \cite{vovk2005conformal} provides a model-agnostic framework for converting the output of an arbitrary prediction model into prediction intervals with a user-specified coverage level. Applying conformal prediction with the absolute-residual nonconformity score 
$s(x,y)=|y-\hat{y}(x)|$  produces prediction intervals with a common width for all test instances   \cite{kato2023review,zhou2025conformal}.  A fixed-width prediction interval cannot adapt to sample-specific uncertainty and therefore fails to distinguish between cases where the regression prediction is more reliable and those where it is not. A standard way to obtain an instance-dependent calibrated interval is the Conformalized Quantile Regression (CQR) algorithm \cite{cqr2019}.
The CQR algorithm is a calibrated regression method that directly finds a prediction interval without any parametric assumption of the prediction distribution.
It consists of a Quantile Regression (QR) \cite{koenker1978regression} followed by a conformalization step.
Although CQR can adapt to heteroscedasticity, training multiple conditional quantiles using the pinball loss may be sensitive to optimization, quantile crossing, and limited data.
Under exchangeability, conformal methods offer finite-sample, distribution-free marginal coverage guarantees without requiring a correct probabilistic model for the data. This combination of flexibility and statistical validity has made conformal prediction an attractive approach to uncertainty quantification in classification and regression tasks. Its application to time-series forecasting, however, is not straightforward because observations collected over time are generally dependent and nonstationary, violating the exchangeability assumption underlying classical conformal guarantees.

Several studies have extended conformal prediction to time-series forecasting, where temporal dependence and distribution shifts violate the exchangeability assumption used by standard conformal methods.  A simple approach is to use a rolling window mechanism where the calibration set is dynamically updated. At every time step, the newest nonconformity score is added and the oldest is removed. This handles nonstationarity by assuming that recent scores are more relevant than old scores. Xu and Xie proposed EnbPI, which constructs sequential prediction intervals using bootstrap ensemble forecasts and a sliding window of recent residuals \cite{xu2021enbpi}. They later introduced SPCI, which models the conditional distribution of future nonconformity scores based on previous scores, allowing the interval width to adapt to temporal changes in forecast uncertainty \cite{xu2023spci}. Gibbs and Candes proposed adaptive conformal inference, which dynamically updates the target miscoverage level and provides long-run coverage control under arbitrary distribution shifts \cite{gibbs2021adaptive}.
 Stankevičiūtė et al. introduced conformal time-series forecasting for recurrent neural networks, calibrating prediction regions across multiple forecast horizons \cite{stankeviciute2021conformal}. Auer et al. proposed HopCPT, which uses modern Hopfield networks to select historical nonconformity scores that are relevant to the current forecasting context \cite{auer2023hopcpt}.
 Despite these advances, most existing time-series conformal methods adapt primarily to changes in the residual distribution over time. They generally do not exploit model-based, input-dependent uncertainty to adapt interval width to the difficulty of the particular forecast instance.
  EnCQR and AEnbMIMOCQR combine CQR with time-series conformal adaptation to obtain heteroscedastic, temporally adaptive intervals  \cite{jensen2022ensemble, sousa2024general}.


In this work, we study instance-dependent conformal prediction for  time-series forecasting. 
We consider probabilistic forecasting models that provide both a point forecast and an input-dependent estimate of predictive uncertainty. The predicted uncertainty is used to normalize the forecast error, producing conformal prediction intervals whose widths adapt to the difficulty of each individual forecast.

Our main contribution is a conformal forecasting framework that combines two complementary forms of adaptation. First, instance-dependent predictive uncertainty is used to normalize nonconformity scores, allowing interval widths to reflect the predicted difficulty of individual forecasts. Second, a rolling calibration window with adaptive conformal inference continuously updates the conformal threshold to account for temporal changes in the residual distribution. The resulting interval width therefore adapts both across instances and over time. We instantiate the framework using Gaussian and mixture-of-Gaussian forecasting models and show that the combined adaptation yields substantially narrower intervals than CQR \cite{cqr2019} while maintaining empirical coverage close to the target level.
\section{Instance- and time-adaptive Conformal Prediction for Time-Series Forecasting}
In this section, we propose a conformal forecasting framework that adapts prediction intervals along two complementary dimensions:
across forecast instances according to their predicted uncertainty, and over time according to changes in the residual distribution. 
Given a probabilistic forecasting model, we first obtain a point
prediction $\hat{y}(x_t)$ and an input-dependent uncertainty scale
$\sigma(x_t)$. We normalize each realized forecasting error by this
scale, allowing the prediction-interval width to vary across instances.
To address temporal nonstationarity, we maintain a rolling window of
normalized nonconformity scores and use Adaptive Conformal Inference (ACI) \cite{gibbs2021adaptive} to update the effective
miscoverage level $\alpha_t$. The resulting prediction interval at time
$t$ is jointly determined by the instance-dependent scale $\sigma(x_t)$
and the temporally adaptive conformal quantile $q_t$.

{\bf A Gaussian regression network.} 
We next describe a probabilistic forecasting model that predicts an input-dependent uncertainty estimate that can be calibrated by the CP algorithm.
Given an input feature vector $x$, the network outputs a mean $\mu(x)$ and a variance $\sigma^2(x)$.
$$ x \rightarrow  ( \mu(x),\sigma^2(x)).
$$
The mean represents the value predicted by the network, while the variance is the level of
uncertainty in the prediction. The network output can be viewed as a Gaussian distribution
in the form of $y|x \sim N (\mu(x), \sigma^2(x))$.
Let  $(x_1,y_1),...,(x_n,y_n)$ be a labeled training dataset. The network is trained by minimizing a negative log-likelihood Gaussian loss function:
\begin{equation}
L(\theta) = -\sum_{i=1}^n\log N ( y_i ; \mu(x_i),  \sigma^2(x_i)).
\end{equation}
The main strength of this model is its ability to estimate an input-dependent variance.
We can then perform an instance-dependent calibration by scaling the standard deviation.

{\bf Mixture-of-Gaussian Experts (MoGE).}
 Mixture-of-experts networks are suitable for time-series forecasting because temporal data often exhibit heterogeneous and time-varying dynamics.
Each expert is associated with an input-dependent variance 
$\sigma^2_i(x)$.
This model assumes that the conditional distribution of the response $y$ given $x$  is a mixture of Gaussians. 
The MoGE network is defined as follows:  
\begin{equation}\label{eq:mog}
    x  \rightarrow  ( w_i(x), \mu_i(x), \sigma^2_i(x)), \hspace{1cm} i=1,...,k. 
\end{equation}
The MoGE network assumes the following MoG conditional density:
\begin{equation}
f(y|x) = \sum_i w_i(x) N ( y ; \mu_i(x), \sigma_i^2 (x)).
\label{eq:mogdensity}
\end{equation}
The mean $\mu_i(x)$ is the prediction of the $i$-th expert,  while the variance $\sigma_i^2(x)$ 
represents its estimated conditional variance.
Given  labeled training data $(x_1,y_1),...,(x_n,y_n)$,
the network is trained by minimizing the negative log-likelihood loss function:
\begin{equation}
L(\theta) = -\sum_{t=1}^n \log (\sum_{i=1}^k w_i(x_t) \mathcal{N}(y_t; \mu_i(x_t),\sigma_i^2(x_t)))
\label{nll}
\end{equation}
 where $\theta$ denotes the set of network parameters.
At inference time, the model prediction is given by:
 \begin{equation}
 \hat{y}(x) = E ( y|x) = \sum w_i(x)\mu_i(x).
 \end{equation}
The law of total variance implies that:
\begin{equation}
\Var(y|x)  = \sum w_i(x) \sigma_i^2(x) +  \sum w_i(x) (\hat{y}(x)-\mu_i(x))^2.
\label{var-moge}
\end{equation}
The first term of (\ref{var-moge}) can be viewed as the within-expert uncertainty and the second term is the between-expert uncertainty. We denote them by
\begin{align}
\sigma_a^2(x) &= \sum_i w_i(x) \sigma_i^2(x), \label{eq:aleat}\\
\sigma_e^2(x) &= \sum_i w_i(x) (\hat{y}(x)-\mu_i(x))^2, \label{eq:epist}
\end{align}
so that $\Var(y|x)=\sigma_a^2(x)+\sigma_e^2(x)$. The within-expert term is the average of the noise levels reported by the individual experts, weighted by the gating probabilities, and the between-expert term measures the disagreement between the expert predictions.

{\bf Instance-dependent conformal calibration.} 
We next propose CP procedure for Gaussian/MoGE regression networks. The calibration is performed by multiplying the estimated conditional variance of the prediction by a scalar $q^2$ that is learned in a calibration phase. In the case of a single Gaussian, multiplying the variance by $q^2$ transforms $\mathcal{N}(\mu(x),\sigma^2(x))$ into $\mathcal{N}(\mu(x),(q\sigma(x))^2)$, a distribution with the same mean and a calibrated variance. In the case of a MoG of the form (\ref{eq:mogdensity}), we form a CP procedure by calibrating the total variance (\ref{var-moge}).    

Let $(x_1,y_1),...,(x_n,y_n)$ be a calibration set and let $s_i = |y_i-\hat{y}(x_i)|/\sigma(x_i)$ be the corresponding 
nonconformity scores.  The calibration value $q$ computed by the CP algorithm is the  
empirical quantile at level
$\frac{\lceil(n+1)(1-\alpha)\rceil}{n}$ of $s_1,...,s_n$.
 In other words, $q$ is the minimal value for which the true value lies within the prediction interval defined by $q$ for at least a  $(1 - \alpha)$ fraction of the calibration set.
Given a test sample $(x,y)$, define $C_q(x)=[\hat{y}(x)-q\sigma(x),\hat{y}(x)+q\sigma(x)]$.
  The CP theory \cite{vovk2005conformal}  guarantees that, under exchangeability, for  test data $(x,y)$, the value $q$ found by the CP algorithm satisfies:
$1-\alpha \le p(y\in C_q(x))$.

We can consider another option to calibrate a MoG density by multiplying the variance of each Gaussian separately, i.e.\ replacing $\sigma_i(x)$ by $q\sigma_i(x)$.
In this case only the within-expert uncertainty is affected by the calibration procedure and the between-expert uncertainty remains unchanged.
 It can be easily verified that to rescale only the within-expert term and leave the between-expert
term as it is, the nonconformity score becomes:
\begin{equation}
  s_i^2 = {\max (0, \frac{(y_i-\hat{y}(x_i))^2 - \sigma_e^2(x_i) }{\sigma_a^2(x_i)})}.
\end{equation}
The calibrated variance term of a test sample is: 
\begin{equation}
\sigma_q^2(x)  = q^2\sigma_a^2(x)+\sigma_e^2(x).
\label{eq:calvar}
\end{equation}

We denote the MoG calibration based on the total variance by CP-MoG and the calibration procedure based on the within-expert variance by CP-MoG-a. 
In the next section, we empirically compare the performance of the two MoG calibration methods on the task of time-series forecasting.    
The proposed instance-dependent conformal prediction framework with temporal adaptation is summarized in Algorithm~1.

{\bf Time-series conformal calibration.} 
In the nonstationary time-series setting considered here, exchangeability is generally violated; 
we therefore use rolling calibration and 
 ACI \cite{gibbs2021adaptive} to adapt the conformal threshold over time and evaluate coverage empirically.
We maintain a sliding calibration window containing the most recent nonconformity scores, initialized using the validation set. Since the forecasting model is multivariate-input/multivariate-output, calibration is performed independently for each channel and forecast horizon. The calibration window is updated causally as the corresponding test residuals become available. 
To further account for temporal distribution shifts, we use ACI \cite{gibbs2021adaptive}, which updates the effective miscoverage level according 
to the following recursion, with parameter $\delta$: 
\begin{equation}   \alpha_{t+1} = \alpha_t + \delta\,(\alpha - \mathrm{err}_t),
  \qquad \mathrm{err}_t = \mathbf{1}\{s_t > q_t\}.
  \label{acieq}
  \end{equation}
Thus, $\sigma(x)$ adapts the interval width to the difficulty of the individual forecast, whereas the time-varying conformal threshold $q_t$
 adapts it to changes in the residual distribution over time.

{\bf Coverage guarantee.}
The classical CP guarantee $1-\alpha \le P(y \in C_q(x))$ requires exchangeability, which is generally violated by temporal dependence and nonstationarity in time series. Instead, our fixed threshold is replaced by the ACI recursion (Eq. \ref{acieq}), which yields the distribution-free long-run guarantee of Gibbs and Candes~\cite{gibbs2021adaptive}: for \emph{any} sequence of scores,
\begin{equation}
\frac{1}{T}\sum_{t=1}^{T} \text{err}_t \;\longrightarrow\; \alpha \quad \text{as } T \to \infty,
\end{equation}
with $\text{err}_t = \mathbf{1}\{s_t > q_t\}$.
Thus, the time-averaged coverage converges to \(1-\alpha\) without requiring exchangeability or a correct forecasting model. Since calibration is performed independently for each channel and forecast horizon, the guarantee applies separately to each corresponding sequence. Unlike classical split-conformal validity, this is a long-run average-coverage guarantee rather than a finite-sample marginal guarantee for each prediction; it also does not provide coverage conditional on the predicted uncertainty or other input characteristics. The instance-dependent normalization affects interval efficiency but not the validity of this guarantee.

\begin{algorithm}[t]
\caption{Instance-Dependent Conformal Prediction with Temporal Adaptation}
\label{alg:vs_aci}
\begin{algorithmic}[1]
\Require Trained forecasting model providing $\hat{y}(x)$ and $\sigma(x)$;
initial calibration-score set $\mathcal{S}_0$;
target miscoverage level $\alpha$;
ACI step size $\delta$;
calibration-window size $W$.
\State Initialize $\alpha_1 \gets \alpha$
\For{$t=1,2,\ldots$}
    \State \!\!\!\!Obtain the prediction   $\hat{y}(x_t)$ and its uncertainty
        $\sigma(x_t)$.
       \State \!\!\!\!Compute the adaptive conformal quantile: \\
    \hspace{1cm}$
    q_t \gets
    \operatorname{Quantile}_{1-\alpha_t}
    \left(\mathcal{S}_{t-1}\right)
    $.
    \State \!\!\!\!Output:  $C_t(x_t)  \gets [\hat{y}(x_t)\!-\!q_t\sigma(x_t),\hat{y}(x_t)\!+\!q_t\sigma(x_t)]$.
    \State \!\!\!\!After $y_t$ becomes available, compute:
    $
    s_t \gets
    \frac{|y_t-\hat{y}(x_t)|}{\sigma(x_t)}
    $.
    \State\!\!\!\!Compute the coverage error:
    $
    \mathrm{err}_t
    \gets
    \mathbf{1}\{s_t>q_t\}.
    $
    \State \!\!\!\!Update the effective miscoverage level using ACI:
    \[
    \alpha_{t+1}
    \gets
    \alpha_t+\delta(\alpha-\mathrm{err}_t)
    \]
    \State \!\!\!\! Update $S_t$ by adding $s_t$ and removing its oldest score.
\EndFor
\end{algorithmic}
\end{algorithm}

\section{Experiments}\label{sec:experiments}

We evaluate the proposed instance- and time-adaptive conformal framework on six multivariate time-series forecasting benchmarks.

\label{sec:experimental_setup}
\textbf{Datasets.}
We evaluate our method on 
four Electricity Transformer Temperature (ETT) datasets (ETTh1, ETTh2, ETTm1, ETTm2)~\cite{informer} and two large-scale benchmarks, Electricity and Traffic~\cite{autoformer},
with $321$ and $862$ channels respectively.

\textbf{Experimental Protocol.} Our experiments follow the standard protocol used in
recent time-series forecasting literature \cite{Yuqietal-2023-PatchTST,liu2023itransformer, wang2024deep}. For all datasets, we use a look-back
window of $96$ and a forecast horizon of $96$.

\textbf{Implementation and Training Details.}
 We used a standard transformer-based state-of-the-art expert model: iTransformer \cite{liu2023itransformer}. It is available from the Time Series Library (TSLib)~\cite{wang2026deep}, with an uncertainty estimation head, as detailed in Section 2.  We trained all models using the Adam optimizer for a maximum of 10 epochs, with early stopping patience set to 3 epochs. The learning rate was set to $\lambda=0.001$. All experiments were conducted on a single NVIDIA A100 80GB GPU. By default, all MoGE configurations utilize three experts, unless otherwise specified.
To handle nonstationarity, we used a sliding calibration window of 1000 scores, initialized from the validation set, and set the ACI parameter to $\delta=0.001$ \cite{gibbs2021adaptive}. Calibration is performed independently for each channel and forecast horizon.

\begin{table}[t]
  \caption{ACI-adapted calibration intervals at a $0.90$ target coverage, aggregated over five training seeds as mean $\pm$ sample standard deviation. Bold marks instance-dependent method eith the narrowest mean width.}
  \label{tab:ett_aci}
  \vspace{0.1cm}
  \centering
  \scalebox{0.85}{
  \begin{tabular}{l  l  r r}
  \hline
   \textbf{Dataset} &  \textbf{Calibration} & \textbf{Coverage} $\uparrow$ & \textbf{Avg. Width} $\downarrow$ \\
  \hline
  \multirow{6}{*}{ETTm1}   &CP-MoG   & $0.901 \pm 0.000$ & $\mathbf{1.670 \pm 0.030}$ \\*
         & CP-MoG-a & $0.901 \pm 0.000$ & $1.671 \pm 0.030$ \\*
    & CP-G  & $0.901 \pm 0.000$ & $1.704 \pm 0.017$ \\*
       & ACI-CQR  & $0.899 \pm 0.002$  & $2.774 \pm 0.215$ \\*
     & ACI-CQR-R & $0.899 \pm 0.001$ & $1.985 \pm 0.059$ \\
      \noalign{\vskip 2pt}
\cdashline{2-4}
\noalign{\vskip 2pt}
       & CP-fixed & $0.901 \pm 0.000$ & $1.773 \pm 0.016$ \\
  \hline
  \multirow{6}{*}{ETTm2} &  CP-MoG   & $0.900 \pm 0.000$ & $\mathbf{1.538 \pm 0.059}$ \\*
       & CP-MoG-a & $0.900 \pm 0.000$ & $\mathbf{1.538 \pm 0.059}$ \\*
      & CP-G  & $0.901 \pm 0.000$ & $1.647 \pm 0.072$ \\*
           & ACI-CQR  & $0.890 \pm 0.007$ & $3.943 \pm 0.763$ \\*
     & ACI-CQR-R& $0.897 \pm 0.001$ & $2.209 \pm 0.605$ \\
      \noalign{\vskip 2pt}
\cdashline{2-4}
\noalign{\vskip 2pt}
       & CP-fixed & $0.899 \pm 0.000$ & ${1.383 \pm 0.012}$ \\*
      \hline
  \multirow{6}{*}{ETTh1} & CP-MoG  & $0.898 \pm 0.001$ & $\mathbf{1.740 \pm 0.004}$ \\*
  & CP-MoG-a & $0.898 \pm 0.001$ & $1.741 \pm 0.004$ \\*
     & CP-G  & $0.898 \pm 0.001$ & $1.762 \pm 0.011$ \\*
             & ACI-CQR & $0.894 \pm 0.009$ & $3.786 \pm 0.168$ \\*
     & ACI-CQR-R& $0.886 \pm 0.007$ & $2.511 \pm 0.228$ \\
      \noalign{\vskip 2pt}
\cdashline{2-4}
\noalign{\vskip 2pt}
     & CP-fixed & $0.902 \pm 0.000$ & $1.990 \pm 0.006$ \\
  \hline
  \multirow{6}{*}{ETTh2}  &CP-MoG   & $0.892 \pm 0.001$ & $\mathbf{1.875 \pm 0.036}$ \\*
     & CP-MoG-a & $0.892 \pm 0.001$ & $1.876 \pm 0.036$ \\*
   &  CP-G   & $0.892 \pm 0.001$ & $1.896 \pm 0.066$ \\*
      & ACI-CQR  & $0.886 \pm 0.009$ & $4.460 \pm 0.271$ \\*
     & ACI-CQR-R & $0.883 \pm 0.011$ & $3.233 \pm 0.644$ \\
      \noalign{\vskip 2pt}
\cdashline{2-4}
\noalign{\vskip 2pt}
       & CP-fixed & $0.885 \pm 0.001$ & $1.650 \pm 0.019$ \\
  \hline
  \multirow{6}{*}{Electricity} & CP-MoG  & $0.896 \pm 0.000$ & $1.104 \pm 0.007$ \\*
   & CP-MoG-a & $0.896 \pm 0.000$ & $\mathbf{1.103 \pm 0.006}$ \\*
   & CP-G  & $0.896 \pm 0.000$ & $1.109 \pm 0.002$ \\*
     & ACI-CQR & $0.894 \pm 0.002$ & $1.517 \pm 0.035$ \\*
   & ACI-CQR-R & $0.892 \pm 0.001$ & $1.316 \pm 0.024$ \\
      \noalign{\vskip 2pt}
\cdashline{2-4}
\noalign{\vskip 2pt}
    & CP-fixed & $0.895 \pm 0.000$ & $1.160 \pm 0.005$ \\
  \hline
  \multirow{6}{*}{Traffic} & CP-MoG  & $0.897 \pm 0.000$ & $1.194 \pm 0.020$ \\*
   & CP-MoG-a & $0.897 \pm 0.000$ & $\mathbf{1.193 \pm 0.020}$ \\*
   & CP-G  & $0.897 \pm 0.000$ & $1.217 \pm 0.001$ \\*
      & ACI-CQR & $0.894 \pm 0.001$ & $1.885 \pm 0.186$ \\*
   & ACI-CQR-R & $0.890 \pm 0.001$ & $1.555 \pm 0.068$ \\
   \noalign{\vskip 2pt}
\cdashline{2-4}
\noalign{\vskip 2pt}
    & CP-fixed & $0.897 \pm 0.000$ & $1.478 \pm 0.019$ \\
  \hline
   \end{tabular}
   }
\end{table}

\textbf{Evaluation measures.} The standard way to evaluate the performance of prediction-interval methods on a given test set $(x_1,y_1),...,(x_n,y_n)$ is by computing the degree of coverage and the average length of the prediction intervals.  
Among methods achieving the target coverage, smaller average interval widths indicate greater efficiency.
The length and coverage are formally defined as:
$$ \textrm{length} = \frac{1}{n} \sum_i | C(x_i) |,
\hspace{0.2cm}  \textrm{coverage} = \frac{1}{n} \sum_i 
{\textbf 1}(y_i \in C(x_i))$$
where $C(x_i)$ is the prediction interval of  $x_i$  and $|C(x_i)|$ is its length.
We report CP results across five random initializations (seeds) of the time-series forecasting model.   


{\bf Compared methods.} 
We evaluated several CP methods to generate instance-dependent prediction intervals.
CP-MoG is based on calibrating the total variance and CP-MoG-a is based on calibrating the within-expert part of the variance. 
CP-G is based on calibrating the variance of a single Gaussian model.
We implemented two variants that combine CQR and ACI. CQR requires training a quantile regression network and calibrating its results.
The first variant, denoted ACI-CQR, keeps the QR network fixed while updating its conformity-score window and ACI level over time \cite{sousa2024general}.
We also implemented a second variant, denoted ACI-CQR-R, where a new QR network is trained for each sliding window. 
 As an ablation study, we also implemented CP-fixed, which corresponds to applying ACI without instance-dependent scaling. It uses the absolute residual as the nonconformity score and therefore produces intervals whose width is determined only by the temporally adapted conformal threshold, without instance-dependent uncertainty scaling.
CP-fixed is a temporally adaptive but not instance-adaptive method; its comparison with the other approaches isolates the contribution of instance-dependent uncertainty scaling, which allows interval widths to reflect the difficulty of individual forecasts.

{\bf Results.} Table \ref{tab:ett_aci} summarizes the calibration results. 
We first see that the empirical coverage obtained with ACI remains close to the target level across all datasets, despite temporal nonstationarity.
 Table \ref{tab:ett_aci} shows that the average interval width (Avg. Width) obtained by a single-Gaussian uncertainty model
 is substantially smaller than that achieved by ACI-CQR. The reported empirical coverage values are close to the target level of $90\%$ in almost all cases.
 MoGE provides an additional improvement by offering a richer estimate of predictive uncertainty.
 In the case of MoGE, we did not observe a significant difference between using the total variance and using only the within-expert component. The nearly identical performance of CP-MoG and CP-MoG-a suggests that, for these datasets and prediction models, the within-expert component dominates the predictive variance.

\noindent\textbf{Impact of variance informativeness.}
 Instance-dependent scaling should be most beneficial when the model’s predictive variance reflects forecast difficulty. We therefore examine whether predicted variance is associated with realized squared error and whether this association helps explain the relative efficiency of CP-MoG and CP-fixed. Table 2 reports Pearson and Spearman correlations, which range from 0.117 to 0.435 and from 0.269 to 0.578, respectively. For five of the six datasets, the Pearson correlation is broadly consistent with the observed efficiency pattern: CP-MoG produces narrower intervals on ETTm1, ETTh1, and Electricity, where the correlation is comparatively higher, but wider intervals on ETTm2 and ETTh2, where it is lower. Traffic is the main exception: despite having the lowest Pearson correlation, CP-MoG substantially outperforms CP-fixed. Its high Spearman correlation suggests that the predicted variance still provides useful rank information about forecast difficulty, even though its linear association with squared error is weak. Overall, the results support variance–error association as a useful diagnostic, while indicating that neither Pearson nor Spearman correlation alone fully determines the efficiency of instance-dependent scaling.

 \begin{table}[t]
  \centering
  \caption{Pearson and Spearman correlations between the model's predictive variance and its realized squared error, per point.}
  \label{tab:pearson_total}
  \scalebox{0.85}{
  \begin{tabular}{l c c}
    \hline
    \textbf{Dataset} & Pearson  & Spearman \\
    \hline
     ETTm1 & $0.340 \pm 0.006$    &    $0.336  \pm 0.007  $\\
    ETTm2 & $0.119 \pm 0.011$    &    $0.269  \pm 0.034 $\\
   ETTh1 & $0.435 \pm 0.019$    &    $0.278 \pm 0.008 $\\
    ETTh2 & $0.133 \pm 0.014$    &    $0.270  \pm 0.031 $\\
    Electricity & $ 0.256 \pm 0.005$ & $0.379 \pm 0.009 $ \\
    Traffic & $0.117 \pm 0.004$ &      $0.578 \pm  0.012 $\\
    \hline
  \end{tabular}
  }
\end{table}

\section{Conclusion}
We introduced an instance-dependent conformal prediction framework for multivariate time-series forecasting that combines model-based uncertainty estimation with rolling calibration. Model-predicted uncertainty adapts the prediction-interval width to the estimated difficulty of each forecasting instance, while rolling calibration accounts for temporal nonstationarity. Across six standard benchmarks, the proposed approach maintained empirical coverage close to the target level while reducing the average interval width by approximately 30\% relative to ACI-CQR-R. Our analysis further indicates that the gains from instance-dependent scaling were generally larger when the predicted variance was informative about forecast difficulty. Although instantiated using ACI, the uncertainty-based scaling mechanism is modular and can be incorporated into other time-series conformal prediction methods.

\section{Compliance with Ethical Standards}
This is a numerical simulation study. The datasets used are publicly available benchmark datasets and do not involve human or animal subjects. No ethical approval was required for this study.

\small
\bibliographystyle{IEEEbib}
\bibliography{paper}

\end{document}